\documentclass[letterpaper]{article}
\usepackage{aaai2027}
\usepackage[hyphens]{url}
\usepackage{graphicx}
\usepackage{natbib}
\usepackage{caption}
\usepackage{amsmath}
\usepackage{amssymb}
\usepackage{booktabs}
\usepackage{multirow}
\usepackage{array}
\usepackage{microtype}
\newcommand{\method}{\textsc{R2MP}}
\newcommand{\R}{\mathbb{R}}

\newcommand{\bestmeanstd}[2]{\shortstack{\textbf{#1}\\[-1pt]{\scriptsize$\pm$#2}}}

\title{SameAs Is Not Enough: Relational Role-Guided Message Passing for \\ Entity Alignment Foundation Models}
\author{
Yuanning Cui\textsuperscript{1,2}, Zequn Sun\textsuperscript{2}\corresponding, Wei Hu\textsuperscript{2,3}, Kexuan Xin\textsuperscript{4},\\
Yanchun Xie\textsuperscript{5}, Ziniu Chen\textsuperscript{5}, Ming Li\textsuperscript{5}, Daoyong Fu\textsuperscript{6}
}
\affiliations{
\textsuperscript{1}School of Computer Science, Nanjing University of Information Science and Technology, Nanjing, China\\
\textsuperscript{2}State Key Laboratory for Novel Software Technology, Nanjing University, Nanjing, China\\
\textsuperscript{3}National Institute of Healthcare Data Science, Nanjing University, Nanjing, China\\
\textsuperscript{4}University of Queensland, Brisbane, Australia\\
\textsuperscript{5}Guangdong OPPO Mobile Telecommunications Corp., Ltd., China\\
\textsuperscript{6}School of Cyber Science and Engineering, Nanjing University of Information Science and Technology, Nanjing, China\\
yncui@nuist.edu.cn, \{sunzq, whu\}@nju.edu.cn, ke.xin@student.uq.edu.au\\
\{xieyanchun, chenziniu1, liming9\}@oppo.com, daoyong.fu@nuist.edu.cn
}

\begin{document}
\maketitle

\begin{abstract}
Entity alignment foundation models aim to align unseen knowledge graph (KG) pairs by using known seed alignments as anchors. However, existing  anchor-conditioned models initialize active anchors uniformly, leaving their heterogeneous structural roles implicit in cross-KG reasoning. To make these roles explicit, we propose \method{}, a relational role-guided message-passing framework that uses query-conditioned role embeddings for anchor initialization and role-pair channels for cross-KG propagation. \method{} clusters all entities in each KG according to their relation-incidence patterns and summarizes each resulting role using a sparse role profile. Role guidance is incorporated at both the representation and propagation levels. At the representation level, a query-conditioned role instantiation module interprets each profile under the current relation context and produces role embeddings for anchor initialization. At the propagation level, a role-pair encoder transforms observed role correspondences into channels for cross-KG message passing. Extensive experiments on 29 EA datasets support the effectiveness and transferability of \method{} across diverse EA settings. 
\end{abstract}

\section{Introduction}
Real-world knowledge is rarely contained in a single knowledge graph (KG). Instead, it is distributed across independently constructed KGs with different entity vocabularies, relation schemas, and structural conventions. Entity alignment (EA), which identifies entities referring to the same real-world object, provides the basic connection required to integrate these fragmented knowledge sources \cite{zeng2021easurvey}. Existing EA methods have achieved substantial progress through translation, graph convolution, neighborhood attention, and structural matching \cite{chen2017mtranse,wang2018gcnalign,sun2018bootea,sun2020alinet,mao2020rrea,mao2021dualamn}. However, they are commonly optimized for a fixed KG pair and must be retrained when the entities or schemas change.

The emergence of KG foundation models changes the objective from solving one EA task to learning a reusable EA model \cite{galkin2024ultra,cui2024kgicl,cui2026eafm}. 
Such a model operates on unseen entities and relations without KG-specific optimization. 
Recent EA foundation models make this possible by using seed alignments as \emph{anchors}: the anchors provide shared reference points from which two KGs can be encoded in parallel. This design substantially shortens the reasoning path between a query entity and its counterpart. More importantly, it elevates seed alignments from supervision labels to computational interfaces through which structural evidence is exchanged across KGs.

This change of role raises a fundamental question that has received limited attention: \emph{what should an anchor communicate?} EAFM initializes active anchors with a uniform representation \cite{cui2026eafm}. Each anchor expresses identity equivalence, yet different correspondences can provide different structural evidence. Uniform initialization leaves these relational roles implicit, motivating anchor representations that explicitly distinguish the evidence relevant to a query.

\begin{figure}[t]
  \centering
  \includegraphics[width=\columnwidth]{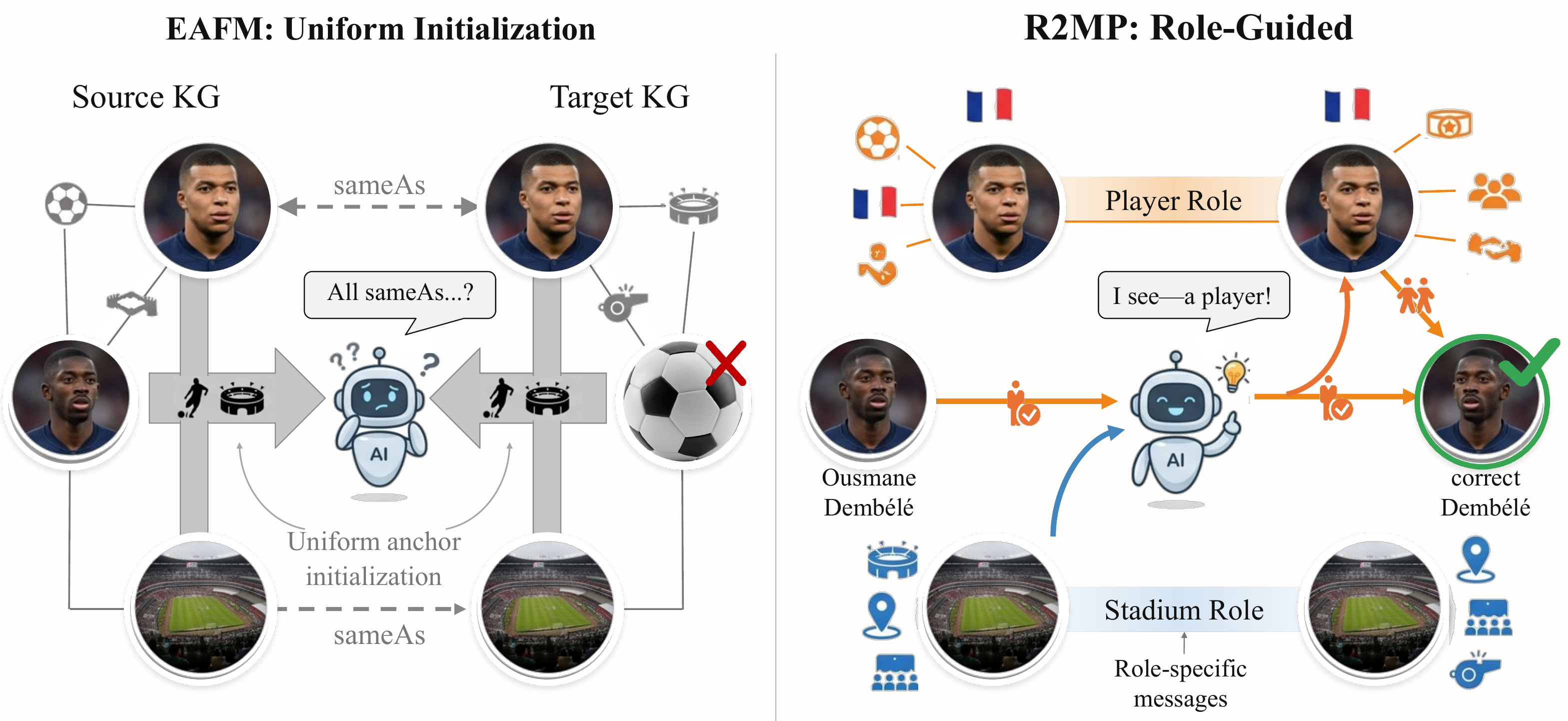}
  \caption{Conceptual illustration of role-guided anchor communication. EAFM uses uniform anchor initialization, whereas \method{} conditions anchor representations and channels on relational roles. The player and stadium labels illustrate relation-incidence patterns.}
  \label{fig:motivation}
\end{figure}

Figure~\ref{fig:motivation} illustrates this distinction for an Ousmane Demb\'el\'e query. An aligned player and an aligned stadium receive the same initial anchor representation, despite their different relation-incidence patterns. \method{} uses these patterns to instantiate query-conditioned roles and separate their cross-KG channels, allowing player-related evidence to remain distinct from stadium-related evidence. Thus, \textit{sameAs} specifies \emph{where} the KGs correspond, whereas relational roles specify \emph{what} each correspondence should communicate.

Addressing this limitation is nontrivial in the foundation-model setting. Role semantics cannot be stored in trainable embedding tables indexed by target entity, relation, or role IDs, because these identifiers change across KG pairs. Moreover, a relational role---a structural role defined here by relation-incidence patterns---has no universal meaning independent of the query: the same neighborhood may provide useful evidence for one query but be irrelevant to another. Finally, the inferred roles participate directly in reasoning rather than remain auxiliary descriptors. A transferable solution must therefore discover roles from the current KGs, interpret them in the current query context, and use them to control cross-KG propagation.

To this end, we propose \method{} (\emph{Relational Role-Guided Message Passing}). Sparse seed alignments do not capture the full structural diversity of a KG, while learned role-ID embeddings cannot transfer across KG pairs. \method{} therefore clusters all entities by relation-incidence patterns, summarizes each role with a sparse role profile, and caches the profiles for all queries. A shared relation encoder interprets these static profiles under the current query by aggregating query-conditioned relation embeddings. The training anchors then identify corresponding source and target roles, from which a shared role-pair encoder synthesizes role-pair channels without matching raw relation IDs. The resulting role embeddings initialize query-relevant anchors, while the role-pair channels type their cross-KG links. A shared entity encoder propagates these messages and produces candidate alignment scores, enabling role-compatible cross-KG reasoning over unseen schemas.

We evaluate \method{} on 29 EA datasets covering different graph scales, densities, languages, and knowledge sources. The experiments show consistent improvements under the transferable evaluation protocol, while controlled studies support the value of relational role modeling beyond merely increasing the number of role-pair channels.

Our contributions are threefold:
\begin{itemize}
    \item This work distinguishes the identity semantics of an anchor from its message semantics, revealing that \textit{sameAs} correctly locates a correspondence but under-specifies what that correspondence should communicate.
    \item Building on this distinction, \method{} derives ID-free relational roles from the current KGs, interprets them for each query, and uses the resulting semantics to govern both anchor initialization and cross-KG propagation.
    \item Experiments across 29 heterogeneous EA datasets, together with controlled ablations and sensitivity analyses, show that structurally meaningful role guidance improves transferable EA with limited computational overhead.
\end{itemize}

\section{Related Work}
\paragraph{Entity alignment.}
Embedding-based EA maps two KGs into comparable representation spaces. MTransE learns cross-lingual transformations \cite{chen2017mtranse}; GCN-Align propagates neighborhood information with graph convolutions \cite{wang2018gcnalign}; and BootEA augments supervision through bootstrapping \cite{sun2018bootea}. RDGCN incorporates relation information through interactions between primal entity graphs and dual relation graphs \cite{wu2019rdgcn}. AliNet aggregates gated multi-hop neighborhoods \cite{sun2020alinet}, RREA explicitly models relational reflection \cite{mao2020rrea}, and Dual-AMN combines dual attention with hard-negative mining \cite{mao2021dualamn}. SelfKG, IMEA, and ClusterEA further study self-supervision, multiple contexts, and scalable training \cite{liu2022selfkg,xin2022imea,gao2022clusterea}. These models motivate strong structural encoders, but they are optimized for each target KG pair.

\paragraph{Transferable KG reasoning and EA foundation models.}
NBFNet formulates link prediction as differentiable path reasoning \cite{zhu2021nbfnet}, and RED-GNN performs query-dependent inductive reasoning over relational digraphs \cite{zhang2022redgnn}. PR4LP transfers multi-source KG representations through joint pretraining and local retraining \cite{sun2023pr4lp}. More recent foundation models remove dependence on a fixed relation vocabulary: ULTRA transfers through a relation graph \cite{galkin2024ultra}, KG-ICL performs universal in-context reasoning with graph prompts \cite{cui2024kgicl}, and TRIX strengthens zero-shot domain transfer by jointly modeling entity and relation interactions \cite{zhang2025trix}. EAFM introduces anchor-conditioned parallel encoding to reduce the long reasoning horizon between disjoint KGs \cite{cui2026eafm}. It initializes active anchors uniformly and propagates their states through relation-aware neighborhoods. ContextEA combines an anchor-bridged cross-KG interaction encoder with a structural calibration decoder \cite{chen2026contextea}.
\method{} makes the structural roles of anchors explicit through query-conditioned initialization and role-pair channels on the current KG pair.

\paragraph{Structural roles and role clustering.}
Structural-role learning represents nodes by their patterns of graph interaction rather than their identities or proximity. 
RolX discovers latent roles from recursively constructed structural features \cite{henderson2012rolx}.
Struc2vec preserves structural identity across distant graph regions \cite{ribeiro2017struc2vec}. GraphWave further captures structural similarity through diffusion-wavelet signatures \cite{donnat2018graphwave}. These studies establish the usefulness of role-based node descriptions, but they primarily learn general-network representations. \citet{wang2022anchorheterogeneity} model degree heterogeneity between matched anchors across networks; our focus is query-conditioned relational roles in anchor communication. In our setting, relational roles are relation-aware supports for cross-KG communication: one-hop relation incidence defines a sparse role profile, role clustering is performed only once during preprocessing, and the resulting roles are instantiated for each query and paired through training anchors.

\begin{figure*}[t]
  \centering
  \includegraphics[width=0.97\textwidth]{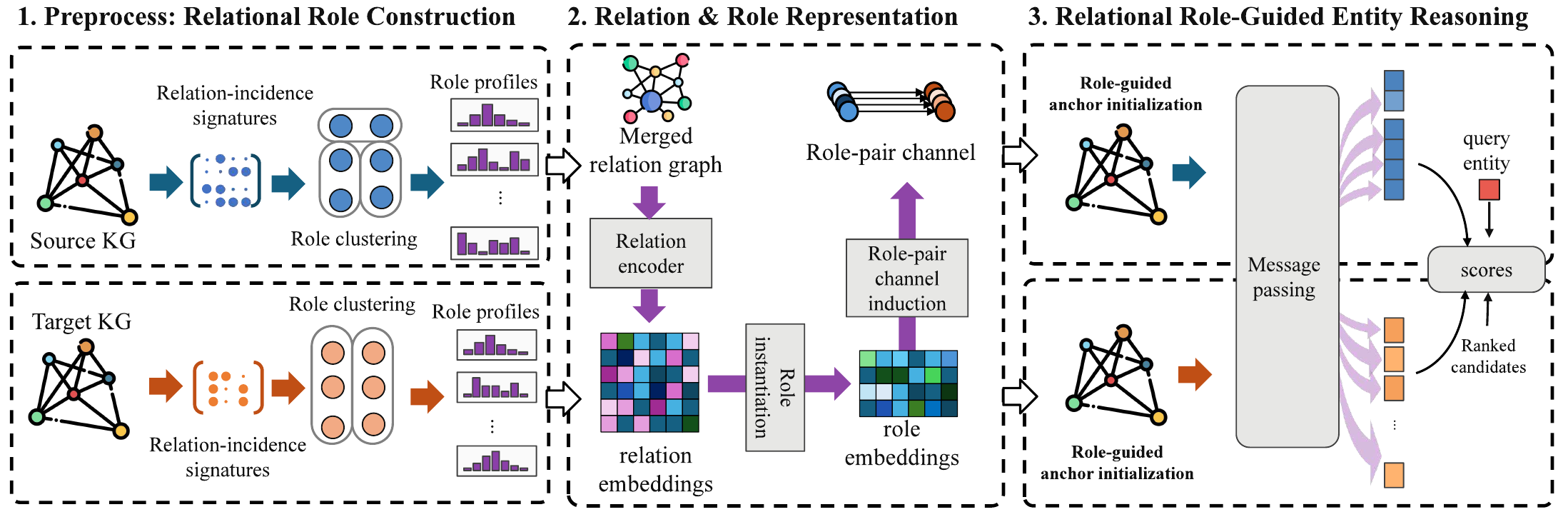}
  \caption{Overview of \method{}. (1) Each KG is independently converted into relation-incidence signatures, clustered, and summarized by role profiles. (2) A merged relation graph produces query-conditioned relation embeddings; role instantiation then yields role embeddings, and observed role pairs induce role-pair channels. (3) The role embeddings initialize anchors in both KGs, while the role-pair channels guide message passing before the query entity is scored against the candidate entities.}
  \label{fig:framework}
\end{figure*}

\section{Methodology}
\label{sec:method}

\subsection{Problem Formulation}
Let $\mathcal G_s=(\mathcal V_s,\mathcal R_s,\mathcal T_s)$ and $\mathcal G_t=(\mathcal V_t,\mathcal R_t,\mathcal T_t)$ denote two KGs, where $\mathcal V_x$, $\mathcal R_x$, and $\mathcal T_x$ are the entity, relation, and triple sets on side $x\in\{s,t\}$. Each triple $(h,r,o)\in\mathcal T_x$ represents a relation $r$ from entity $h$ to entity $o$. A seed alignment set $\mathcal A_{\mathrm{tr}}=\{(a_i^s,a_i^t)\}_{i=1}^{M}$ is available, where $a_i^s\in\mathcal V_s$, $a_i^t\in\mathcal V_t$, and $a_i^s\equiv a_i^t$; these pairs serve as training anchors during message passing.
The task considered in this work is \emph{transferable entity alignment}. Given a query $q\in\mathcal V_s$, the model ranks all candidates in $\mathcal V_t$ to identify the equivalent entity; target-to-source ranking is defined symmetrically. Model parameters are pretrained on source KG pairs and directly applied to target KG pairs without parameter updates. The target KG structures and seed alignments are available, whereas the test alignments are not. Trainable embedding tables indexed by target entity, relation, or role identifiers are not permitted.

\subsection{Framework Overview}
Figure~\ref{fig:framework} presents the three-stage architecture of \method{}. We build on EAFM's merged relation graph and parallel reasoning framework \cite{cui2026eafm}, adding relation-incidence role profiles and query-conditioned role instantiation. The resulting role embeddings guide anchor initialization, while role-pair features determine cross-KG message content and gating. First, source and target entities are independently clustered by their relation-incidence signatures, producing sparse role profiles that are cached for reuse. Second, a shared relation encoder propagates the query signal over the merged relation graph to obtain relation embeddings. Role instantiation combines these embeddings with the cached profiles to produce query-conditioned role embeddings, and the role pairs observed through training anchors are encoded as role-pair channels. Third, the role embeddings initialize query-relevant anchors in both KGs, while the role-pair channels guide message passing; the resulting entity embeddings are used to score the query against target candidates. We write $\mathcal G_x=(\mathcal V_x,\mathcal R_x,\mathcal T_x)$ for KG side $x\in\{s,t\}$ and omit the fixed query $q$ from the notation of query-conditioned embeddings, where $g$, $p$, $\ell$, and $d$ index a role, a role pair, a layer, and the hidden dimension. Variables are italic, vectors and matrices bold upright, sets calligraphic, and fixed labels upright; parameters without a layer superscript are layer-shared. Standard normalization and dropout are omitted from the equations.

\subsection{Relational Role Construction}
\label{sec:partition}
The first module provides query-independent structural supports for subsequent role reasoning. Roles should be derived from the complete KG rather than only from seed alignments, whose limited coverage may omit important structural patterns. Inspired by structural-role learning \cite{henderson2012rolx,ribeiro2017struc2vec}, we characterize entities by one-hop relation incidence. The resulting roles organize structural evidence without introducing trainable embeddings indexed by role IDs.

For side $x\in\{s,t\}$, we augment each relation with its inverse, forming $\mathcal R_x^{\pm}=\mathcal R_x\cup\mathcal R_x^{-1}$ and triples $\mathcal T_x^{\pm}$. The one-hop relation-incidence vector of $v\in\mathcal V_x$ is
\begin{equation}
\mathbf b_x(v)=
\left[\mathbb I\!\left[\exists u:(v,r,u)\in\mathcal T_x^{\pm}\right]
\right]_{r\in\mathcal R_x^{\pm}},
\label{eq:signature}
\end{equation}
where $\mathbb I[\cdot]$ is the indicator function, $\mathbf b_x(v)\in\{0,1\}^{|\mathcal R_x^{\pm}|}$, and $[\mathbf b_x(v)]_r$ denotes its $r$-th entry. Binary incidence suppresses counts, while inverse relations preserve direction.

To adapt role granularity to schema size while limiting fragmentation, the number of roles grows sublinearly:
\begin{equation}
C_x=\left\lceil\alpha\sqrt{|\mathcal R_x^{\pm}|}\right\rceil,
\label{eq:groups}
\end{equation}
where $\alpha>0$ controls granularity and $C_x$ is the role count. The relation dimensions are disjoint across KGs, so each KG is clustered independently. Nonzero incidence vectors are $\ell_2$-normalized, while zero vectors, if any, are left unchanged. The resulting vectors undergo Bisecting K-Means and spherical refinement, yielding the role assignment $c_x:\mathcal V_x\rightarrow\{1,\ldots,C_x\}$. The profile of role $g$ is
\begin{equation}
\pi_{x,g}(r)=
\frac{\sum_{v:c_x(v)=g}[\mathbf b_x(v)]_r}
{\max\!\left(\sum_{v:c_x(v)=g}\|\mathbf b_x(v)\|_1,1\right)},
\qquad r\in\mathcal R_x^{\pm}.
\label{eq:profile}
\end{equation}
Thus, $\pi_{x,g}(r)$ is the proportion of entity--relation incidence events within role $g$ attributed to relation $r$. These sparse, ID-free role profiles are constructed once and reused for every query.

\subsection{Query-Conditioned Role Embeddings}
\label{sec:instantiate}
The profiles specify which relations characterize a role, but not their relevance to the current query. We therefore interpret each static profile $\pi_{x,g}(\cdot)$ online to obtain a query-conditioned role embedding $\mathbf z_{x,g}$ without repeating role clustering.

\paragraph{Merged relation graph.}
We adopt the transferable relation graph of EAFM \cite{cui2026eafm} to construct a shared query-conditioned space. Each directed interaction $\xi=(j,\tau,i)\in\mathcal I_{\mathrm R}$ connects relation node $j$ to relation node $i$ with type $\tau$, which records a head--head, head--tail, tail--head, tail--tail, or inverse interaction. The relation embedding is initialized as
\begin{equation}
\mathbf r_i^{(0)}=
\begin{cases}
\mathbf 1_d, & r_i\text{ is incident to }q,\\
\mathbf 0_d, & \text{otherwise}
\end{cases},
\label{eq:relinit}
\end{equation}
where $\mathbf 1_d$ and $\mathbf 0_d$ are the all-ones and all-zeros vectors in $\R^d$. For edge $\xi=(j,\tau,i)$, the message vector and gate are
\begin{align}
\bar{\mathbf r}_\xi^{(\ell)}
&=\mathbf r_j^{(\ell)}+\mathbf t_\tau^{\mathrm R,(\ell)},\\
\beta_\xi^{(\ell)}
&=\sigma\!\left((\mathbf w_\beta^{(\ell)})^\top
[\bar{\mathbf r}_\xi^{(\ell)}\oplus\mathbf r_i^{(\ell)}]\right),
\label{eq:relmessage}
\end{align}
where $\sigma$ is the sigmoid function, $\oplus$ is concatenation, $\mathbf t_\tau^{\mathrm R,(\ell)}\in\R^d$ is a layer-specific interaction-type vector, and $\mathbf w_\beta^{(\ell)}\in\R^{2d}$ is the gate vector at layer $\ell$; thus $\beta_\xi^{(\ell)}\in(0,1)$. Relation $i$ is updated by
\begin{equation}
\mathbf r_i^{(\ell+1)}=
\mathbf W_{\mathrm R}^{(\ell)}\mathbf r_i^{(\ell)}+
\sum_{\xi=(j,\tau,i)\in\mathcal I_{\mathrm R}}
\beta_\xi^{(\ell)}\mathbf U_{\mathrm R}^{(\ell)}\bar{\mathbf r}_\xi^{(\ell)},
\label{eq:relencode}
\end{equation}
where $\mathbf W_{\mathrm R}^{(\ell)},\mathbf U_{\mathrm R}^{(\ell)}\in\R^{d\times d}$ are learnable transformations of the current relation embedding and incoming message at layer $\ell$. We use $\mathbf r_i$ to denote the final relation embedding.

\paragraph{Role instantiation.}
It connects relation-level semantics to anchor communication. Structural weights encode representativeness. Relation embeddings encode query relevance:
\begin{equation}
\mathbf z_{x,g}=\mathbf W_x
\sum_{r\in\mathcal R_x^{\pm}}
\pi_{x,g}(r)\mathbf r_r,
\label{eq:roleembedding}
\end{equation}
where $\mathbf W_x\in\R^{d\times d}$ is a learnable side-specific projection and $\mathbf z_{x,g}\in\R^d$ is the query-conditioned role embedding. No parameter is indexed by a role ID, and all are shared across datasets.

\subsection{Relational Role-Guided Propagation}
\label{sec:propagation}
Role embeddings act at two positions: initialization controls what anchors inject, while role-pair channels control how evidence crosses the KGs.

\paragraph{Role-pair channel induction.}
Independently discovered roles have no cross-KG correspondence. Anchors reveal the observed pairs
\begin{equation}
\mathcal P=\left\{
\bigl(c_s(a^s),c_t(a^t)\bigr):(a^s,a^t)\in\mathcal A_{\mathrm{tr}}
\right\}.
\label{eq:rolepairs}
\end{equation}
For $p=(g_s,g_t)$, a shared role-pair encoder combines the two role embeddings:
\begin{equation}
\mathbf a_p=\operatorname{MLP}_{\mathrm A}
\bigl(\mathbf z_{s,g_s},\mathbf z_{t,g_t}\bigr),
\label{eq:channel}
\end{equation}
where the learnable encoder $\operatorname{MLP}_{\mathrm A}:\R^d\times\R^d\rightarrow\R^d$ combines the sum, elementwise absolute difference, and Hadamard product of its inputs. It is shared across role pairs and datasets. For anchor $(a^s,a^t)$, define $\operatorname{rp}(a^s,a^t)=(c_s(a^s),c_t(a^t))$; its two directed links use $\mathbf a_{\operatorname{rp}(a^s,a^t)}$.

\paragraph{Role-guided initialization.}
For a fixed hop radius $k$, the parallel encoder activates anchors within $k$ hops of $q$ and their aligned counterparts, forming the query-relevant anchor set $\mathcal A_q$. Entity embeddings are initialized by
\begin{equation}
\mathbf h_v^{(0)}=
\begin{cases}
\mathbf 1_d, & v=q,\\
\mathbf z_{x,c_x(v)}, & v\in\mathcal A_q\cap\mathcal V_x,\ x\in\{s,t\},\\
\mathbf 0_d, & \text{otherwise}.
\end{cases}
\label{eq:init}
\end{equation}
Thus, initialization supplies role-aware content, and the role-pair channels preserve it across KGs.

\paragraph{Parallel entity encoding.}
Let $\mathcal T_q$ contain the factual triples and typed anchor links used for query $q$. Their edge features are
\begin{equation}
\mathbf f_\eta=
\begin{cases}
\mathbf r_\eta, & \eta\in\mathcal R_s^{\pm}\cup\mathcal R_t^{\pm},\\
\mathbf a_\eta, & \eta\in\mathcal P
\end{cases},
\label{eq:edgefeature}
\end{equation}
where $\eta$ is an edge type and $\mathbf f_\eta\in\R^d$ is the edge feature instantiated by either a within-KG relation embedding or a role-pair channel. Each incoming edge additively composes its source and type features, with gate
\begin{equation}
\gamma_{u\eta}^{(\ell)}
=\sigma\!\left((\mathbf w_\gamma^{(\ell)})^\top
\phi\!\left(
\mathbf W_{\mathrm h}^{(\ell)}\mathbf h_u^{(\ell)}
\oplus\mathbf W_{\mathrm f}^{(\ell)}\mathbf f_\eta
\right)\right),
\label{eq:entitymessage}
\end{equation}
where $\phi$ is LeakyReLU, $\mathbf W_{\mathrm h}^{(\ell)},\mathbf W_{\mathrm f}^{(\ell)}\in\R^{d_{\mathrm a}\times d}$ and $\mathbf w_\gamma^{(\ell)}\in\R^{2d_{\mathrm a}}$ are learnable parameters specific to layer $\ell$, and $d_{\mathrm a}$ is the attention dimension. The entity update is
\begin{equation}
\mathbf h_v^{(\ell+1)}
=\mathbf h_v^{(\ell)}+
\mathbf W_{\mathrm E}^{(\ell)}\!\sum_{(u,\eta,v)\in\mathcal T_q}
\gamma_{u\eta}^{(\ell)}(\mathbf h_u^{(\ell)}+\mathbf f_\eta),
\label{eq:entitygnn}
\end{equation}
where $\mathbf W_{\mathrm E}^{(\ell)}\in\R^{d\times d}$ is the learnable message projection at layer $\ell$. The encoder is shared by both KGs and all datasets.

\subsection{Interaction and Alignment Learning}
Let $\mathbf h_v$ denote the final embedding of entity $v$. The alignment score is
\begin{equation}
\operatorname{score}(q,v)=
\mathbf W_{\mathrm o}[|\mathbf h_q-\mathbf h_v|\oplus\mathbf h_v],
\label{eq:score}
\end{equation}
where $\mathbf W_{\mathrm o}\in\R^{1\times 2d}$ is a learnable output projection. For a batch $\mathcal B$ of positive pairs, with $v^+$ denoting the counterpart of $q$, training minimizes
\begin{equation}
\mathcal L=\mathcal L_{s\rightarrow t}+\mathcal L_{t\rightarrow s}.
\label{eq:loss}
\end{equation}
The source-to-target term is
\begin{equation}
\mathcal L_{s\rightarrow t}=-\frac{1}{|\mathcal B|}
\sum_{(q,v^+)\in\mathcal B}
\log\frac{\exp(\operatorname{score}(q,v^+))}
{\sum_{v\in\mathcal V_t}\exp(\operatorname{score}(q,v))},
\label{eq:directionloss}
\end{equation}
where $\mathcal L_{s\rightarrow t}$ is the full-candidate cross-entropy.
$\mathcal L_{t\rightarrow s}$ is defined symmetrically.
During training, we remove the current positive pair $(q,v^+)$ from $\mathcal A_{\mathrm{tr}}$ before constructing $\mathcal A_q$ and $\mathcal T_q$, preventing both endpoint initialization and direct anchor links while retaining all other anchors as context.

\subsection{Transferability and Complexity}
\paragraph{Transferability.}
KG-specific entity and relation IDs, role assignments, and role pairs index only locally constructed inputs. All learned encoders are shared, with $\mathbf W_s$ and $\mathbf W_t$ distinguishing the two graph sides. Hence, unseen vocabularies and different graph or role-set sizes change the inputs, not the model parameters.

\paragraph{Complexity.}
Let $Q_x=\sum_{v\in\mathcal V_x}\|\mathbf b_x(v)\|_0$ denote the number of nonzero entity--relation incidences on side $x$, $Z=\sum_{x\in\{s,t\}}\sum_{g=1}^{C_x}\|\pi_{x,g}\|_0$ the total number of nonzero role-profile entries, and $J_x$ the number of clustering iterations, where $\|\cdot\|_0$ counts nonzeros. The one-time role construction costs $\mathcal O\!\left(\sum_{x\in\{s,t\}}(|\mathcal T_x|+Q_x+J_xC_xQ_x)\right)$, and its cached assignments, profiles, and role pairs require $\mathcal O(|\mathcal V_s|+|\mathcal V_t|+Z+|\mathcal P|)$ storage. After relation embeddings are obtained, the additional per-query cost is
\begin{equation}
\mathcal O\!\left(
Zd+(C_s+C_t+|\mathcal P|)d^2
\right).
\label{eq:rolecomplexity}
\end{equation}
The added parameters are $\mathcal O(d^2)$ and do not depend on KG or role-set sizes. Because \method{} changes only the features of existing anchors, the asymptotic message-passing and candidate-scoring costs remain unchanged. Table~\ref{tab:efficiency} reports the empirical overhead.

\section{Experiments}
\subsection{Setup}
\paragraph{Datasets.}
Following the transferable evaluation protocol of \citet{cui2026eafm}, we evaluate on 29 EA datasets from the OpenEA, SRPRS, and DBP benchmark groups. 
OpenEA contains 16 cross-KG and cross-lingual datasets at the 15K and 100K scales \cite{sun2020openea}.
SRPRS contains eight 15K datasets with different density patterns \cite{guo2019rsn}.
DBP contains three cross-lingual DBP15K datasets \cite{sun2017jape} and two 100K cross-source datasets. 
D--W-15K-V1 and EN--DE-15K-V1 are the two source datasets. Detailed entity, relation, and factual-triple statistics for every KG are provided in Appendix~\ref{app:dataset-statistics}. We use each benchmark's predefined train/validation/test splits and pretrain the model on these two source datasets. We report frozen transfer with no parameter updates, labeled \emph{pretrain} in the tables, and target-specific finetuning using each benchmark's training alignments, labeled \emph{finetune}. Of the 29 reported datasets, 27 are unseen during pretraining; Appendix~\ref{app:additional-results} reports their aggregate results.

\paragraph{Evaluation protocols.}
For each test query, we rank entities in the opposite KG using $\operatorname{score}(q,v)$ under the filtered setting. Specifically, entities that participate in the training seed alignments are removed from the candidate set so that known alignments are not treated as negatives; the ground-truth counterpart of the current query is always retained. The filtering set is constructed exclusively from training seed alignments, without exposing validation or test alignments. We report mean reciprocal rank (MRR), the mean of the reciprocal ranks of the correct counterparts, and Hits@$K$ (H@$K$), the proportion of queries for which the correct counterpart appears among the top $K$ candidates. We use H@1 and H@10 throughout.

\paragraph{Baselines.}
We use the published comparison protocol and baseline results of \citet{cui2026eafm} and include two ULTRA-based baselines \cite{galkin2024ultra}. ULTRA-LP applies the original ULTRA model to EA by treating EA as \textit{sameAs} link prediction. ULTRA-EA retrains ULTRA from scratch on the same EA source datasets and configurations as EAFM.

\paragraph{Implementation details.}
Our implementation uses PyTorch and PyTorch Geometric. 
All experiments are conducted on NVIDIA RTX A6000 GPUs (48 GB). 
The relation and entity encoders each contain six layers with hidden dimension 32; the attention dimension is $d_{\mathrm a}=5$. We use two-hop anchor contexts, batch size 32, Adam with learning rate $5\times10^{-4}$ and weight decay $10^{-4}$, and exponential learning-rate decay of 0.995. Models are pretrained for 100 epochs. Role granularity uses $\alpha=1$ unless varied explicitly. For role clustering, we use k-means++ initialization, terminate upon convergence or after 100 iterations, and remove empty clusters followed by label reindexing. For the main benchmark comparisons and ablation study, we report means over four seeds (1234, 2345, 2027, and 2028), with sample standard deviations in the main comparison. Each finetuned run is initialized from the pretrained checkpoint and optimized on the target training alignments for five epochs with learning rate $5\times10^{-4}$.

\begin{table*}[!t]
\centering
\footnotesize
\setlength{\tabcolsep}{2.2pt}
\caption{Grouped EA performance in MRR/H@1/H@10. Published baselines are reproduced from EAFM. For \method{}, each cell shows the four-seed mean above its sample standard deviation. Bold denotes the best result in each setting.}
\label{tab:baselines}
\begin{tabular*}{\textwidth}{@{\extracolsep{\fill}}l|ccc|ccc|ccc|ccc}
\toprule
\multirow{2}{*}{Method}
& \multicolumn{3}{c|}{OpenEA}
& \multicolumn{3}{c|}{SRPRS}
& \multicolumn{3}{c|}{DBP}
& \multicolumn{3}{c}{Average} \\
& MRR & H@1 & H@10
& MRR & H@1 & H@10
& MRR & H@1 & H@10
& MRR & H@1 & H@10 \\
\midrule
\multicolumn{13}{c}{\emph{Frozen transfer}} \\
\midrule
ULTRA-LP & 0.013 & 0.001 & 0.037 & 0.017 & 0.001 & 0.045 & 0.013 & 0.001 & 0.033 & 0.014 & 0.001 & 0.038 \\
ULTRA-EA (pretrain) & 0.477 & 0.385 & 0.635 & 0.350 & 0.241 & 0.557 & 0.203 & 0.107 & 0.379 & 0.395 & 0.297 & 0.569 \\
EAFM (pretrain) & 0.602 & 0.517 & 0.764 & 0.530 & 0.426 & 0.735 & 0.294 & 0.214 & 0.452 & 0.529 & 0.440 & 0.702 \\
\midrule
\method{} (pretrain) & \bestmeanstd{0.711}{0.005} & \bestmeanstd{0.634}{0.006} & \bestmeanstd{0.855}{0.005} & \bestmeanstd{0.668}{0.007} & \bestmeanstd{0.579}{0.008} & \bestmeanstd{0.834}{0.004} & \bestmeanstd{0.392}{0.060} & \bestmeanstd{0.320}{0.045} & \bestmeanstd{0.528}{0.090} & \bestmeanstd{0.644}{0.012} & \bestmeanstd{0.564}{0.010} & \bestmeanstd{0.792}{0.018} \\
\midrule
\multicolumn{13}{c}{\emph{Target-specific finetuning}} \\
\midrule
ULTRA-EA (finetune) & 0.509 & 0.416 & 0.691 & 0.380 & 0.271 & 0.587 & 0.223 & 0.137 & 0.409 & 0.424 & 0.328 & 0.614 \\
EAFM (finetune) & 0.656 & 0.573 & 0.814 & 0.605 & 0.508 & 0.792 & 0.464 & 0.394 & 0.662 & 0.609 & 0.524 & 0.782 \\
\midrule
\method{} (finetune) & \bestmeanstd{0.778}{0.001} & \bestmeanstd{0.708}{0.001} & \bestmeanstd{0.906}{0.001} & \bestmeanstd{0.721}{0.001} & \bestmeanstd{0.640}{0.001} & \bestmeanstd{0.872}{0.001} & \bestmeanstd{0.739}{0.009} & \bestmeanstd{0.652}{0.009} & \bestmeanstd{0.893}{0.008} & \bestmeanstd{0.755}{0.001} & \bestmeanstd{0.680}{0.001} & \bestmeanstd{0.894}{0.001} \\
\bottomrule
\end{tabular*}
\end{table*}

\begin{table*}[!t]
\centering
\footnotesize
\setlength{\tabcolsep}{3.5pt}
\caption{Detailed MRR results across graph characteristics. Results of \method{} are averaged over four seeds, and all category scores are recomputed from per-dataset results under common memberships. Bold denotes the best result.}
\label{tab:category-results}
\begin{tabular}{l
  >{\centering\arraybackslash}p{0.105\textwidth}
  >{\centering\arraybackslash}p{0.105\textwidth}|
  >{\centering\arraybackslash}p{0.105\textwidth}
  >{\centering\arraybackslash}p{0.105\textwidth}|
  >{\centering\arraybackslash}p{0.105\textwidth}
  >{\centering\arraybackslash}p{0.105\textwidth}}
\toprule
\multirow{2}{*}{Method}
& \multicolumn{2}{c|}{Graph Density}
& \multicolumn{2}{c|}{Graph Scale}
& \multicolumn{2}{c}{Heterogeneity} \\
& V1 (Sparse) & V2 (Dense) & 15K & 100K & Cross-KG & Cross-Lingual \\
\midrule
ULTRA-EA (pretrain) & 0.361 & 0.509 & 0.393 & 0.398 & 0.496 & 0.301 \\
ULTRA-EA (finetune) & 0.391 & 0.540 & 0.420 & 0.432 & 0.530 & 0.325 \\
\midrule
EAFM (pretrain) & 0.517 & 0.639 & 0.532 & 0.523 & 0.597 & 0.465 \\
EAFM (finetune) & 0.551 & 0.727 & 0.602 & 0.622 & 0.677 & 0.545 \\
\midrule
\method{} (pretrain) & 0.608 & 0.786 & 0.640 & 0.652 & 0.727 & 0.567 \\
\method{} (finetune) & \textbf{0.653} & \textbf{0.864} & \textbf{0.754} & \textbf{0.758} & \textbf{0.797} & \textbf{0.717} \\
\bottomrule
\end{tabular}
\vspace{-8pt}
\end{table*}

\subsection{Main Results}
\label{sec:rq1}
Table~\ref{tab:baselines} follows the grouped MRR/H@1/H@10 presentation of EAFM. 
First, under frozen transfer, \method{} leads the baselines on every benchmark group and overall. Because most evaluation datasets are unseen during pretraining, these results suggest that role-guided communication learned from the source datasets remains useful across changes in graph scale, language, and knowledge source. The largest relative MRR improvement over EAFM appears on DBP, where relation vocabularies and graph origins are especially heterogeneous, consistent with our motivation for explicitly modeling heterogeneous anchor roles under cross-KG schema mismatch. The gains also hold across all three ranking metrics, indicating improvements in both top-rank precision and broader candidate retrieval. Per-dataset results in Appendix~\ref{app:detailed-results} show local variation but preserve this benchmark-level trend.

\paragraph{Target-specific finetuning.}
Table~\ref{tab:baselines} also compares target-specific finetuning with frozen transfer. Finetuning provides moderate gains on OpenEA and SRPRS but substantially larger improvements on DBP, consistent with target anchors being particularly useful for adapting to source-specific or language-specific schema conventions. \method{} remains the strongest of the compared foundation models both before and after finetuning. The overall MRR increases from 0.644 to 0.755. The absolute gains are 0.067 on OpenEA, 0.053 on SRPRS, and 0.347 on DBP, showing that adaptation is especially beneficial where frozen transfer is most challenging. Appendix~\ref{app:additional-results} further compares finetuned \method{} with supervised EA models.

\paragraph{Performance across dataset characteristics.}
Table~\ref{tab:category-results} reorganizes per-dataset results by graph density, scale, and heterogeneity under a unified aggregation protocol. Density averages use the V1 and V2 subsets of OpenEA and SRPRS, whereas scale and heterogeneity results use all benchmarks. Under frozen transfer, \method{} outperforms pretrained EAFM in every category and remains ahead of finetuned EAFM. Its advantage spans sparse and dense graphs and is larger on the latter, supporting robustness across density regimes without implying identical gains.
Performance remains stable as graph size and candidate space increase: frozen MRR is 0.640 on 15K datasets and 0.652 on 100K datasets. Cross-lingual alignment is more challenging than cross-KG alignment, yet \method{} retains its advantage. Finetuning narrows the gap between the settings, consistent with target anchors adapting the communication interface to local schema and language conventions.

\subsection{Ablation Study}
\label{sec:rq2}
\paragraph{Ablation settings.}
Table~\ref{tab:ablation} compares the full \method{} model with three controlled variants. \emph{w/o role-guided initialization} retains role construction and role-pair channels, but replaces the query-conditioned anchor embeddings in Equation~\eqref{eq:init} with one role-agnostic embedding, testing whether roles should determine \emph{what} anchors inject. Conversely, \emph{w/o role-pair channels} retains role-guided initialization but replaces the channels in Equation~\eqref{eq:edgefeature} with a homogeneous \textit{sameAs} channel, testing whether roles should control \emph{how} evidence crosses the KGs. \emph{w/ random grouping} preserves the full model's role count but randomly assigns entities before the same profile construction, instantiation, and propagation steps. EAFM is rerun as the reference with uniform anchor initialization.

\begin{table}[!htbp]
\centering
\setlength{\tabcolsep}{4pt}
\caption{Ablation study across benchmark groups. All rows, including the EAFM rerun, report four-seed means. DBP denotes the five additional EA datasets. MRR standard deviations are reported in Appendix~\ref{app:additional-results}.}
\label{tab:ablation}
\resizebox{\columnwidth}{!}{
\begin{tabular}{lcccccc}
\toprule
\multirow{2}{*}{Method}
& \multicolumn{2}{c}{OpenEA}
& \multicolumn{2}{c}{SRPRS}
& \multicolumn{2}{c}{DBP} \\
\cmidrule(lr){2-3}
\cmidrule(lr){4-5}
\cmidrule(lr){6-7}
& MRR & H@10 & MRR & H@10
& MRR & H@10 \\
\midrule
Full \method{}
& \textbf{0.711} & \textbf{0.855}
& \textbf{0.668} & \textbf{0.834}
& \textbf{0.392} & 0.528 \\
\midrule
w/o role-guided initialization
& 0.675 & 0.825
& 0.631 & 0.807
& 0.391 & \textbf{0.554} \\
w/o role-pair channels
& 0.623 & 0.780
& 0.554 & 0.759
& 0.242 & 0.377 \\
w/ random grouping
& 0.687 & 0.834
& 0.655 & 0.824
& 0.364 & 0.487 \\
\midrule
EAFM (rerun)
& 0.575 & 0.740
& 0.528 & 0.729
& 0.260 & 0.397 \\
\bottomrule
\end{tabular}}
\vspace{-8pt}
\end{table}

\paragraph{Ablation results.}
Removing either role-guided initialization or role-pair channels lowers overall performance. Removing role-pair channels causes the larger MRR decrease in every group, showing the importance of role-specific cross-KG propagation. Removing role-guided initialization lowers MRR on OpenEA and SRPRS but leaves DBP MRR nearly unchanged and increases its H@10. Its contribution therefore varies by benchmark and metric.
Random grouping retains relation profiles, query-conditioned instantiation, and role-pair channels, explaining its strong performance relative to EAFM. Relation-incidence clustering further raises overall MRR from 0.623 to 0.644, with gains in all three groups. These results support the role-conditioned pathway and structurally informed grouping. Appendix~\ref{app:additional-results} reports the corresponding four-seed variability.

\subsection{Further Analysis}
\label{sec:rq3}

\begin{figure}[!htbp]
\centering
\includegraphics[width=\columnwidth,trim=57bp 181bp 92.5bp 77bp,clip]{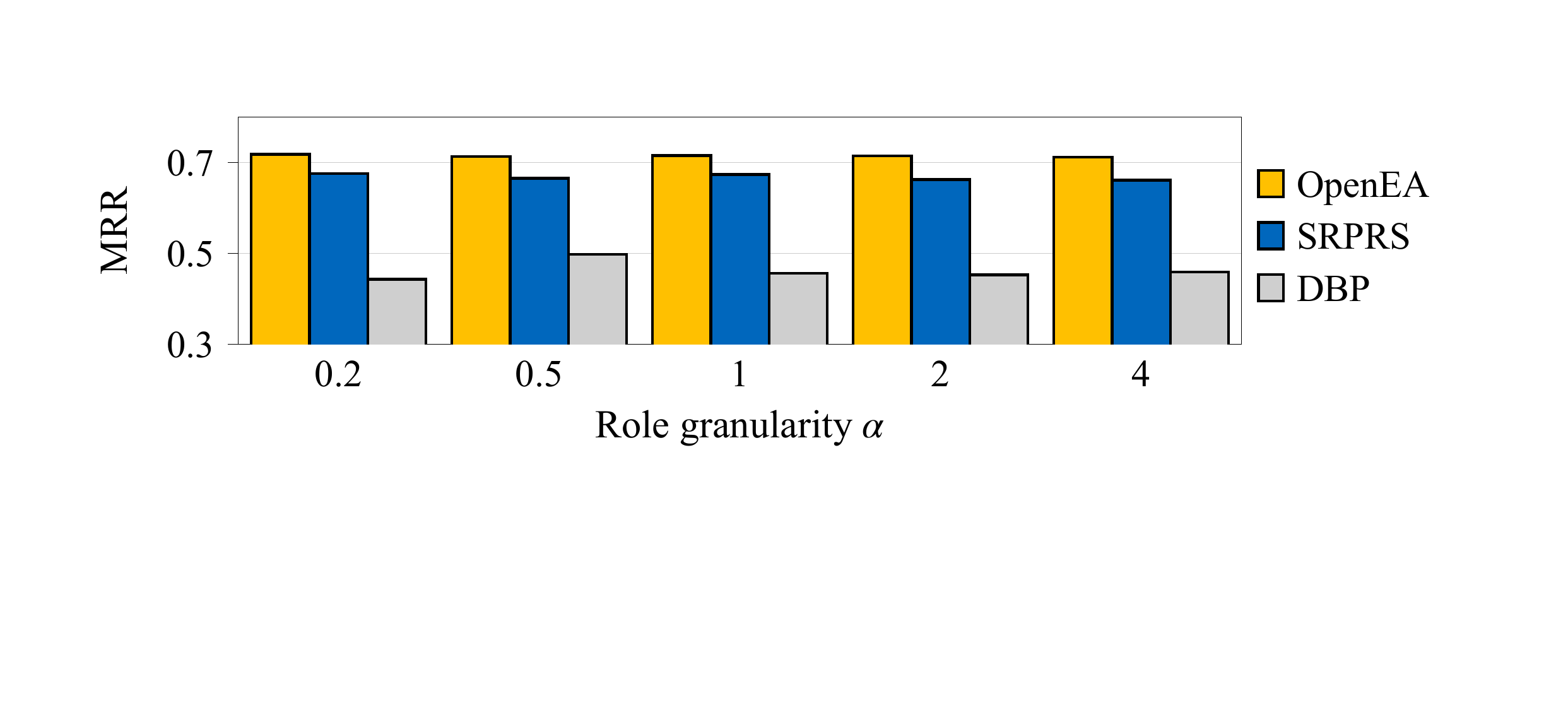}
\caption{MRR under different relational-role granularities.}
\label{fig:alpha}
\vspace{-8pt}
\end{figure}

\paragraph{Role granularity.}
Figure~\ref{fig:alpha} reports average MRR at different role granularities. OpenEA and SRPRS remain relatively stable, whereas DBP peaks at $\alpha=0.5$ and stays below this peak at finer granularities, with a slight rebound at $\alpha=4$. DBP's heterogeneous relation vocabularies may benefit from more specific roles, but increasingly fine partitions reduce the anchor support available to each role-pair channel. We use $\alpha=1$ as a balanced default across groups.

\begin{figure}[!htbp]
\centering
\IfFileExists{figures/ea_rate.pdf}{
  \includegraphics[width=\columnwidth,trim=68bp 56bp 160bp 188bp,clip]{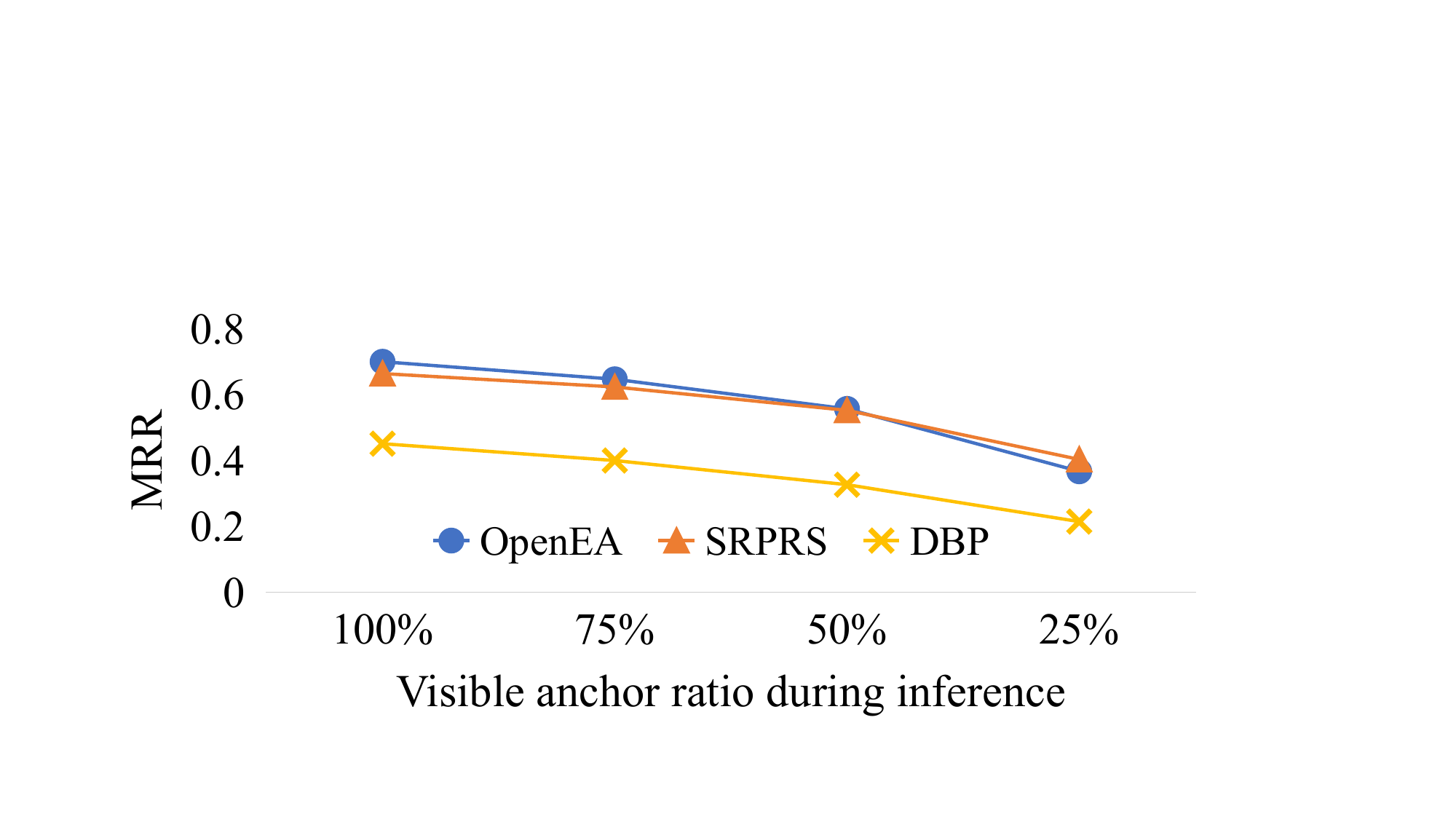}
}{
  \fbox{\parbox[c][0.16\textheight][c]{0.91\columnwidth}{\centering
  Placeholder for the inference-time anchor-availability curves\\[3pt]
  Benchmark-level MRR at 25--100\% visibility}}
}
\caption{MRR under different inference-time anchor ratios.}
\label{fig:anchor-visibility}
\vspace{-8pt}
\end{figure}

\paragraph{Inference-time anchor availability.}
Figure~\ref{fig:anchor-visibility} evaluates one fixed checkpoint while progressively reducing the training seed alignments visible as anchors during inference. Performance degrades smoothly under moderate removal but falls more sharply once anchor support becomes sparse, with DBP showing the largest proportional decline from full to 25\% anchor visibility. Because role profiles are always constructed from the complete KGs, this decline primarily reflects reduced cross-KG correspondence coverage rather than changes to within-KG role descriptions.

\paragraph{Computational efficiency.}
Table~\ref{tab:efficiency} separates one-time role discovery from inference. Role clustering is inexpensive and cached across queries; the role pathway adds neither per-query retrieval nor reclustering. Overall inference overhead is $0.8\%$ relative to EAFM. The overhead does not systematically increase with graph scale and becomes negligible when entity encoding and candidate scoring dominate. The modest increase on relation-rich graphs is consistent with sparse-profile aggregation and channel instantiation, while the larger relative overhead on SRPRS mainly reflects its shorter baseline runtime.

\begin{table}[!htbp]
\centering
\setlength{\tabcolsep}{2.5pt}
\caption{Efficiency comparison. Role clustering is one-time preprocessing.}
\label{tab:efficiency}
\resizebox{\columnwidth}{!}{
\begin{tabular}{llrrrrr}
\toprule
\multirow{2}{*}{Breakdown} & \multirow{2}{*}{Subset} & \multirow{2}{*}{\# Datasets} & \multirow{2}{*}{\begin{tabular}[c]{@{}c@{}}Clustering\\(s/KG)\end{tabular}}
& \multicolumn{2}{c}{Inference (s/dataset)} & \multirow{2}{*}{Overhead} \\
\cmidrule(lr){5-6}
& & & & EAFM & \method{} & \\
\midrule
\multirow{4}{*}{Benchmark}
& OpenEA  & 16 & 1.9 & 455.6 & 455.5 & $0.0\%$ \\
& SRPRS   &  8 & 0.8 & 111.1 & 117.1 & $+5.4\%$ \\
& DBP     &  5 & 8.8 & 677.1 & 687.1 & $+1.5\%$ \\
& Overall & 29 & 2.8 & 398.8 & 402.1 & $+0.8\%$ \\
\midrule
\multirow{2}{*}{Scale}
& 15K & 19 & 2.9 & 196.8 & 202.0 & $+2.7\%$ \\
& 100K & 10 & 2.6 & 782.6 & 782.3 & $0.0\%$ \\
\midrule
\multirow{3}{*}{\begin{tabular}[c]{@{}l@{}}Relation\\count\end{tabular}}
& L ($\leq 300$)   &  7 & 1.3 & 296.1 & 296.4 & $+0.1\%$ \\
& M ($301$--$600$) & 16 & 1.5 & 353.3 & 355.7 & $+0.7\%$ \\
& H ($>600$)       &  6 & 8.0 & 639.8 & 649.2 & $+1.5\%$ \\
\bottomrule
\end{tabular}}
\end{table}

\section{Conclusion}
In this work, we show that the homogeneous \textit{sameAs} relation captures anchor identity but under-specifies the structural evidence that anchors should communicate in transferable entity alignment. We therefore propose \method{}, which derives ID-free relational roles from relation-incidence patterns, instantiates them under the current query, and constructs role-pair channels for cross-KG message passing. Experiments on 29 heterogeneous EA datasets, together with ablation and sensitivity studies, demonstrate the effectiveness, robustness, and efficiency of role-guided anchor initialization and propagation. The detailed results also highlight complementary benefits: frozen models transfer across graph families, while target-specific finetuning brings the largest gains on difficult cross-lingual pairs in the DBP benchmark. Future work will investigate soft or hierarchical role assignments, richer multi-hop role profiles, and compositional mechanisms that generalize to unseen role-pair correspondences.

\section*{Acknowledgments}
This work was supported by the National Natural Science Foundation of China (Grant No. 6260074102); the Jiangsu Provincial Natural Science Foundation for Young Scholars (Grant No. BK20260773); the Startup Foundation for Introducing Talent of NUIST (Grant No. 1133142601017); the National Natural Science Foundation of China (Grant No. 62406136); the Natural Science Foundation of Jiangsu Province (Grant No. BK20241246); the National Natural Science Foundation of China (Grant No. 62401270); and the Natural Science Foundation of Jiangsu Province (Grant No. BK20240706).

\clearpage
\bibliography{references}
\clearpage
\appendix
\setcounter{secnumdepth}{1}
\makeatletter
\setlength{\@fptop}{0pt}
\makeatother

\newcommand{\statgroup}[2]{\multirow[c]{#2}{*}{#1}}
\newcommand{\statrow}[9]{& #1 & #2 & #3 & #4 & #5 & #6 & #7 & #8 & #9\\}
\newcommand{\datasetstatdata}{  \statgroup{OpenEA}{16}
  \statrow{EN--DE-15K-V1}{DBpedia (EN)}{15,000}{215}{47,676}{DBpedia (DE)}{15,000}{131}{50,419}
  \statrow{EN--DE-15K-V2}{DBpedia (EN)}{15,000}{169}{84,867}{DBpedia (DE)}{15,000}{96}{92,632}
  \statrow{EN--FR-15K-V1}{DBpedia (EN)}{15,000}{267}{47,334}{DBpedia (FR)}{15,000}{210}{40,864}
  \statrow{EN--FR-15K-V2}{DBpedia (EN)}{15,000}{193}{96,318}{DBpedia (FR)}{15,000}{166}{80,112}
  \statrow{D--W-15K-V1}{DBpedia}{15,000}{248}{38,265}{Wikidata}{15,000}{169}{42,746}
  \statrow{D--W-15K-V2}{DBpedia}{15,000}{167}{73,983}{Wikidata}{15,000}{121}{83,365}
  \statrow{D--Y-15K-V1}{DBpedia}{15,000}{165}{30,291}{YAGO3}{15,000}{28}{26,638}
  \statrow{D--Y-15K-V2}{DBpedia}{15,000}{72}{68,063}{YAGO3}{15,000}{21}{60,970}
  \statrow{EN--DE-100K-V1}{DBpedia (EN)}{100,000}{381}{335,359}{DBpedia (DE)}{100,000}{196}{336,240}
  \statrow{EN--DE-100K-V2}{DBpedia (EN)}{100,000}{323}{622,588}{DBpedia (DE)}{100,000}{170}{629,395}
  \statrow{EN--FR-100K-V1}{DBpedia (EN)}{100,000}{400}{309,607}{DBpedia (FR)}{100,000}{300}{258,285}
  \statrow{EN--FR-100K-V2}{DBpedia (EN)}{100,000}{379}{649,902}{DBpedia (FR)}{100,000}{287}{561,391}
  \statrow{D--W-100K-V1}{DBpedia}{100,000}{413}{293,990}{Wikidata}{100,000}{261}{251,708}
  \statrow{D--W-100K-V2}{DBpedia}{100,000}{318}{616,457}{Wikidata}{100,000}{239}{588,203}
  \statrow{D--Y-100K-V1}{DBpedia}{100,000}{287}{294,188}{YAGO3}{100,000}{32}{400,518}
  \statrow{D--Y-100K-V2}{DBpedia}{100,000}{230}{576,547}{YAGO3}{100,000}{31}{865,265}
  \midrule
  \statgroup{SRPRS}{8}
  \statrow{D--W-V1}{DBpedia (EN)}{15,000}{253}{38,421}{Wikidata (EN)}{15,000}{144}{40,159}
  \statrow{D--W-V2}{DBpedia (EN)}{15,000}{220}{68,598}{Wikidata (EN)}{15,000}{135}{75,465}
  \statrow{D--Y-V1}{DBpedia (EN)}{15,000}{223}{33,748}{YAGO3 (EN)}{15,000}{30}{36,569}
  \statrow{D--Y-V2}{DBpedia (EN)}{15,000}{205}{70,545}{YAGO3 (EN)}{15,000}{30}{95,768}
  \statrow{EN--DE-V1}{DBpedia (EN)}{15,000}{222}{38,363}{DBpedia (DE)}{15,000}{120}{37,377}
  \statrow{EN--DE-V2}{DBpedia (EN)}{15,000}{209}{57,541}{DBpedia (DE)}{15,000}{120}{60,616}
  \statrow{EN--FR-V1}{DBpedia (EN)}{15,000}{221}{36,508}{DBpedia (FR)}{15,000}{177}{33,532}
  \statrow{EN--FR-V2}{DBpedia (EN)}{15,000}{217}{71,929}{DBpedia (FR)}{15,000}{174}{66,760}
  \midrule
  \statgroup{DBP}{5}
  \statrow{ZH--EN}{DBpedia (ZH)}{66,469}{2,830}{153,929}{DBpedia (EN)}{98,125}{2,317}{237,674}
  \statrow{JA--EN}{DBpedia (JA)}{65,744}{2,043}{164,373}{DBpedia (EN)}{95,680}{2,096}{233,319}
  \statrow{FR--EN}{DBpedia (FR)}{66,858}{1,379}{192,191}{DBpedia (EN)}{105,889}{2,209}{278,590}
  \statrow{D--W-100K}{DBpedia}{100,000}{330}{463,294}{Wikidata}{100,000}{220}{448,774}
  \statrow{D--Y-100K}{DBpedia}{100,000}{302}{428,952}{YAGO3}{100,000}{31}{502,563}
}

\newcommand{\resultgroup}[2]{\multirow[c]{#2}{*}{#1}}
\newcommand{\resultrow}[5]{& #1 & #2 & #3 & #4 & #5\\}
\newcommand{\detailedresultdata}{  \resultgroup{OpenEA}{16}
  \resultrow{D--W-15K-V1}{0.604 & 0.502 & 0.795}{0.582 & 0.477 & 0.777}{\textbf{0.700} & \textbf{0.606} & \textbf{0.867}}{\textbf{0.702} & \textbf{0.610} & \textbf{0.866}}
  \resultrow{D--W-15K-V2}{0.738 & 0.657 & 0.890}{0.753 & 0.672 & 0.908}{\textbf{0.850} & \textbf{0.785} & \textbf{0.962}}{\textbf{0.879} & \textbf{0.823} & \textbf{0.973}}
  \resultrow{D--Y-15K-V1}{0.636 & 0.555 & 0.770}{0.664 & 0.589 & 0.787}{\textbf{0.749} & \textbf{0.684} & \textbf{0.852}}{\textbf{0.801} & \textbf{0.739} & \textbf{0.903}}
  \resultrow{D--Y-15K-V2}{0.950 & 0.928 & 0.987}{0.959 & 0.940 & 0.990}{\textbf{0.973} & \textbf{0.960} & \textbf{0.996}}{\textbf{0.977} & \textbf{0.966} & \textbf{0.996}}
  \resultrow{EN--DE-15K-V1}{0.737 & 0.653 & 0.900}{0.729 & 0.645 & 0.890}{\textbf{0.790} & \textbf{0.714} & \textbf{0.934}}{\textbf{0.793} & \textbf{0.718} & \textbf{0.938}}
  \resultrow{EN--DE-15K-V2}{0.765 & 0.697 & 0.889}{0.805 & 0.746 & 0.914}{\textbf{0.887} & \textbf{0.844} & \textbf{0.963}}{\textbf{0.918} & \textbf{0.883} & \textbf{0.978}}
  \resultrow{EN--FR-15K-V1}{0.533 & 0.408 & 0.782}{0.528 & 0.402 & 0.778}{\textbf{0.635} & \textbf{0.519} & \textbf{0.859}}{\textbf{0.676} & \textbf{0.565} & \textbf{0.885}}
  \resultrow{EN--FR-15K-V2}{0.460 & 0.345 & 0.686}{0.572 & 0.446 & 0.814}{\textbf{0.696} & \textbf{0.585} & \textbf{0.895}}{\textbf{0.820} & \textbf{0.736} & \textbf{0.963}}
  \resultrow{D--W-100K-V1}{0.459 & 0.363 & 0.650}{0.514 & 0.416 & 0.711}{\textbf{0.539} & \textbf{0.438} & \textbf{0.737}}{\textbf{0.624} & \textbf{0.528} & \textbf{0.808}}
  \resultrow{D--W-100K-V2}{0.437 & 0.357 & 0.590}{0.630 & 0.547 & 0.791}{\textbf{0.614} & \textbf{0.521} & \textbf{0.785}}{\textbf{0.818} & \textbf{0.750} & \textbf{0.942}}
  \resultrow{D--Y-100K-V1}{0.694 & 0.609 & 0.853}{0.730 & 0.656 & 0.873}{\textbf{0.760} & \textbf{0.684} & \textbf{0.902}}{\textbf{0.794} & \textbf{0.728} & \textbf{0.919}}
  \resultrow{D--Y-100K-V2}{0.762 & 0.693 & 0.888}{0.876 & 0.837 & 0.946}{\textbf{0.897} & \textbf{0.858} & \textbf{0.962}}{\textbf{0.943} & \textbf{0.919} & \textbf{0.982}}
  \resultrow{EN--DE-100K-V1}{0.520 & 0.438 & 0.682}{0.557 & 0.472 & 0.728}{\textbf{0.571} & \textbf{0.487} & \textbf{0.739}}{\textbf{0.624} & \textbf{0.539} & \textbf{0.796}}
  \resultrow{EN--DE-100K-V2}{0.594 & 0.518 & 0.736}{0.674 & 0.609 & 0.796}{\textbf{0.717} & \textbf{0.651} & \textbf{0.836}}{\textbf{0.802} & \textbf{0.744} & \textbf{0.904}}
  \resultrow{EN--FR-100K-V1}{0.364 & 0.264 & 0.572}{0.431 & 0.327 & 0.647}{\textbf{0.445} & \textbf{0.346} & \textbf{0.648}}{\textbf{0.532} & \textbf{0.429} & \textbf{0.743}}
  \resultrow{EN--FR-100K-V2}{0.378 & 0.289 & 0.552}{0.491 & 0.391 & 0.684}{\textbf{0.552} & \textbf{0.453} & \textbf{0.739}}{\textbf{0.739} & \textbf{0.652} & \textbf{0.898}}
  \midrule
  \resultgroup{SRPRS}{8}
  \resultrow{D--W-V1}{0.340 & 0.233 & 0.559}{0.431 & 0.322 & 0.647}{\textbf{0.503} & \textbf{0.401} & \textbf{0.705}}{\textbf{0.566} & \textbf{0.458} & \textbf{0.785}}
  \resultrow{D--W-V2}{0.633 & 0.534 & 0.827}{0.719 & 0.631 & 0.885}{\textbf{0.810} & \textbf{0.733} & \textbf{0.944}}{\textbf{0.862} & \textbf{0.800} & \textbf{0.967}}
  \resultrow{D--Y-V1}{0.421 & 0.302 & 0.665}{0.483 & 0.366 & 0.719}{\textbf{0.526} & \textbf{0.418} & \textbf{0.738}}{\textbf{0.580} & \textbf{0.471} & \textbf{0.789}}
  \resultrow{D--Y-V2}{0.662 & 0.557 & 0.861}{0.821 & 0.751 & 0.949}{\textbf{0.831} & \textbf{0.760} & \textbf{0.954}}{\textbf{0.906} & \textbf{0.859} & \textbf{0.983}}
  \resultrow{EN--DE-V1}{0.514 & 0.414 & 0.710}{0.555 & 0.459 & 0.744}{\textbf{0.590} & \textbf{0.493} & \textbf{0.772}}{\textbf{0.634} & \textbf{0.541} & \textbf{0.806}}
  \resultrow{EN--DE-V2}{0.704 & 0.610 & 0.876}{0.762 & 0.689 & 0.893}{\textbf{0.789} & \textbf{0.713} & \textbf{0.920}}{\textbf{0.834} & \textbf{0.773} & \textbf{0.937}}
  \resultrow{EN--FR-V1}{0.378 & 0.272 & 0.596}{0.405 & 0.290 & 0.638}{\textbf{0.483} & \textbf{0.377} & \textbf{0.692}}{\textbf{0.516} & \textbf{0.407} & \textbf{0.732}}
  \resultrow{EN--FR-V2}{0.589 & 0.487 & 0.784}{0.666 & 0.559 & 0.866}{\textbf{0.816} & \textbf{0.738} & \textbf{0.945}}{\textbf{0.874} & \textbf{0.812} & \textbf{0.974}}
  \midrule
  \resultgroup{DBP}{5}
  \resultrow{ZH--EN}{\textbf{0.157} & 0.090 & \textbf{0.291}}{0.327 & 0.252 & 0.540}{0.155 & \textbf{0.098} & 0.267}{\textbf{0.631} & \textbf{0.524} & \textbf{0.828}}
  \resultrow{JA--EN}{0.147 & 0.080 & 0.283}{0.332 & 0.257 & 0.543}{\textbf{0.203} & \textbf{0.131} & \textbf{0.348}}{\textbf{0.664} & \textbf{0.560} & \textbf{0.850}}
  \resultrow{FR--EN}{0.139 & 0.077 & 0.261}{0.343 & 0.258 & 0.572}{\textbf{0.172} & \textbf{0.108} & \textbf{0.294}}{\textbf{0.694} & \textbf{0.591} & \textbf{0.875}}
  \resultrow{D--W-100K}{0.453 & 0.350 & 0.657}{0.602 & 0.535 & 0.788}{\textbf{0.673} & \textbf{0.580} & \textbf{0.838}}{\textbf{0.829} & \textbf{0.761} & \textbf{0.944}}
  \resultrow{D--Y-100K}{0.573 & 0.472 & 0.771}{0.718 & 0.668 & 0.867}{\textbf{0.757} & \textbf{0.682} & \textbf{0.893}}{\textbf{0.876} & \textbf{0.823} & \textbf{0.967}}
}

\twocolumn[
\section{Dataset Statistics}
\label{app:dataset-statistics}
\begingroup
\footnotesize
\begin{center}
\footnotesize
\renewcommand{\arraystretch}{1.08}
\captionof{table}{Dataset statistics. Ent., Rel., and Facts denote the numbers of entities, relations, and factual triples, respectively.}
\label{tab:dataset-statistics}
\setlength{\tabcolsep}{3.0pt}
\begin{tabular*}{\textwidth}{@{\extracolsep{\fill}}cl lrrr lrrr@{}}
\toprule
\multirow{2}{*}{Benchmark} & \multirow{2}{*}{Dataset} & \multicolumn{4}{c}{KG 1} & \multicolumn{4}{c}{KG 2}\\
\cmidrule(lr){3-6}\cmidrule(lr){7-10}
& & Graph & Ent. & Rel. & Facts & Graph & Ent. & Rel. & Facts\\
\midrule
\datasetstatdata
\bottomrule
\end{tabular*}
\end{center}
\endgroup
]

\paragraph{Benchmark coverage.}
Table~\ref{tab:dataset-statistics} summarizes the 29 datasets: 16 from OpenEA, eight from SRPRS, and five from DBP. Each row reports the graph sources and the numbers of entities, relations, and factual triples on both sides. The collection covers cross-lingual DBpedia pairs, DBpedia--Wikidata alignment, and DBpedia--YAGO alignment, with graph sizes ranging from about 15K to 106K entities per side.

\paragraph{Density variation.}
The V1/V2 pairs expose different neighborhood densities for the same graph sources and entity scale. For example, the two EN--DE-15K graphs contain 47,676 and 50,419 facts in V1, compared with 84,867 and 92,632 in V2. Their relation counts do not increase with the number of facts. This distinction separates the amount of local evidence from the diversity of relation types, both of which affect the role profiles available to the model.
\newpage
\paragraph{Schema imbalance.}
Equal entity counts do not imply comparable relation vocabularies. In OpenEA D--Y-100K-V1, DBpedia has 287 relation types and YAGO3 has 32, although both contain 100,000 entities. The fact counts also differ, at 294,188 and 400,518. Such pairs require correspondence evidence to cross schemas with different granularities rather than match relation identifiers directly.

\paragraph{Scale and relation diversity.}
The DBP cross-lingual pairs contain roughly 66K--106K entities per side and between 1,379 and 2,830 relation types. Their vocabularies are much larger than those of several 100K pairs. Graph scale and relation diversity therefore represent distinct sources of variation. The grouped results in Table~\ref{tab:category-results}, together with the per-dataset results in Appendix~\ref{app:detailed-results}, show how performance changes across these complementary characteristics.
\clearpage

\twocolumn[
\section{Per-Dataset Results}
\label{app:detailed-results}
\begingroup
\footnotesize
\begin{center}
\footnotesize
\renewcommand{\arraystretch}{1.08}
\captionof{table}{Per-dataset comparison with EAFM under frozen-transfer and target-specific finetuning settings.}
\label{tab:detailed-results}
\setlength{\tabcolsep}{2.0pt}
\begin{tabular*}{\textwidth}{@{\extracolsep{\fill}}cl*{12}{c}@{}}
\toprule
\multirow{3}{*}{Benchmark} & \multirow{3}{*}{Dataset}
& \multicolumn{6}{c}{EAFM}
& \multicolumn{6}{c}{\method{}}\\
\cmidrule(lr){3-8}\cmidrule(lr){9-14}
& & \multicolumn{3}{c}{Frozen transfer}
& \multicolumn{3}{c}{Finetuned}
& \multicolumn{3}{c}{Frozen transfer}
& \multicolumn{3}{c}{Finetuned}\\
\cmidrule(lr){3-5}\cmidrule(lr){6-8}\cmidrule(lr){9-11}\cmidrule(lr){12-14}
& & MRR & H@1 & H@10 & MRR & H@1 & H@10 & MRR & H@1 & H@10 & MRR & H@1 & H@10\\
\midrule
\detailedresultdata
\bottomrule
\end{tabular*}
\end{center}
\endgroup
]

\paragraph{Frozen transfer.}
Table~\ref{tab:detailed-results} reports all three ranking metrics for each dataset. EAFM values are from the original paper; \method{} values are four-seed means. Bold marks the better mean for each metric within the same setting. \method{} exceeds EAFM in frozen-transfer MRR on 28 of the 29 datasets. The exception is ZH--EN, where MRR is 0.155 versus 0.157 and H@10 is 0.267 versus 0.291, while H@1 improves from 0.090 to 0.098.

\paragraph{Density effects.}
The V1/V2 comparisons reveal substantial variation within benchmark families. For example, frozen MRR on SRPRS D--W rises from 0.503 in V1 to 0.810 in V2. OpenEA D--Y-15K-V2 already reaches 0.973 before finetuning, leaving less room for improvement than sparser or more heterogeneous pairs.
\newpage
\paragraph{Target-specific adaptation.}
Finetuned \method{} exceeds finetuned EAFM in MRR on all 29 datasets. Its largest gains over its own frozen model occur on the DBP cross-lingual pairs: MRR increases from 0.155 to 0.631 on ZH--EN, from 0.203 to 0.664 on JA--EN, and from 0.172 to 0.694 on FR--EN. Target supervision is thus particularly useful for these difficult transfer cases.

\paragraph{Variation in adaptation gains.}
Large gains also occur on OpenEA D--W-100K-V2 (0.614 to 0.818) and EN--FR-100K-V2 (0.552 to 0.739). In contrast, MRR changes only from 0.973 to 0.977 on D--Y-15K-V2 and from 0.790 to 0.793 on EN--DE-15K-V1. Improvements also differ by metric: D--W-15K-V1 slightly improves in MRR but changes from 0.867 to 0.866 in H@10. The detailed results complement the averages by showing where adaptation helps most and where performance is already near a plateau.
\clearpage

\twocolumn[
\section{Additional Experimental Results}
\label{app:additional-results}
\begingroup
\footnotesize
\begin{center}
\captionof{table}{Four-seed ablation MRR (mean $\pm$ sample standard deviation).}
\label{tab:ablation-variability}
\setlength{\tabcolsep}{4pt}
\begin{tabular*}{\textwidth}{@{\extracolsep{\fill}}lcccc@{}}
\toprule
Method & OpenEA & SRPRS & DBP & Overall \\
\midrule
Full \method{} & $0.711\pm0.005$ & $0.668\pm0.007$ & $0.392\pm0.060$ & $0.644\pm0.012$ \\
w/o role-guided initialization & $0.675\pm0.017$ & $0.631\pm0.018$ & $0.391\pm0.072$ & $0.614\pm0.025$ \\
w/o role-pair channels & $0.623\pm0.023$ & $0.554\pm0.014$ & $0.242\pm0.072$ & $0.538\pm0.027$ \\
w/ random grouping & $0.687\pm0.006$ & $0.655\pm0.008$ & $0.364\pm0.065$ & $0.623\pm0.009$ \\
EAFM (rerun) & $0.575\pm0.014$ & $0.528\pm0.014$ & $0.260\pm0.033$ & $0.507\pm0.014$ \\
\bottomrule
\end{tabular*}
\end{center}
\begin{center}
\captionof{table}{Frozen transfer on 27 held-out dataset instances (four-seed mean $\pm$ sample standard deviation).}
\label{tab:unseen27}
\setlength{\tabcolsep}{14pt}
\begin{tabular}{lccc}
\toprule
Method & MRR & H@1 & H@10 \\
\midrule
EAFM (rerun) & $0.495\pm0.016$ & $0.407\pm0.016$ & $0.665\pm0.015$ \\
\method{} & $0.637\pm0.013$ & $0.557\pm0.011$ & $0.784\pm0.020$ \\
\bottomrule
\end{tabular}
\end{center}
\begin{center}
\captionof{table}{Target-specific EA performance in MRR/H@10. RREA and Dual-AMN report seed 1234; \method{} reports the four-seed mean. Bold denotes the best result in each column.}
\label{tab:supervised-ea}
\setlength{\tabcolsep}{3pt}
\begin{tabular*}{\textwidth}{@{\extracolsep{\fill}}ll*{8}{c}@{}}
\toprule
\multirow{2}{*}{Method} & \multirow{2}{*}{Scoring}
& \multicolumn{2}{c}{OpenEA} & \multicolumn{2}{c}{SRPRS}
& \multicolumn{2}{c}{DBP} & \multicolumn{2}{c}{Overall} \\
\cmidrule(lr){3-4}\cmidrule(lr){5-6}\cmidrule(lr){7-8}\cmidrule(lr){9-10}
& & MRR & H@10 & MRR & H@10 & MRR & H@10 & MRR & H@10 \\
\midrule
RREA & Cosine & 0.765 & 0.893 & 0.726 & 0.866 & 0.754 & 0.910 & 0.752 & 0.888 \\
Dual-AMN & Cosine & 0.782 & 0.898 & 0.736 & 0.866 & 0.728 & 0.874 & 0.760 & 0.885 \\
RREA & CSLS & 0.793 & 0.911 & 0.747 & \textbf{0.880} & \textbf{0.786} & \textbf{0.928} & 0.779 & \textbf{0.906} \\
Dual-AMN & CSLS & \textbf{0.807} & \textbf{0.916} & \textbf{0.755} & 0.880 & 0.759 & 0.895 & \textbf{0.785} & 0.902 \\
\method{} (finetune) & Learned & 0.778 & 0.906 & 0.721 & 0.872 & 0.739 & 0.893 & 0.755 & 0.894 \\
\bottomrule
\end{tabular*}
\end{center}
\endgroup
]

\paragraph{Ablation variability.}
Table~\ref{tab:ablation-variability} complements Table~\ref{tab:ablation} with four-seed MRR means and sample standard deviations. Removing role-pair channels lowers overall MRR from 0.644 to 0.538, compared with 0.614 when role-guided initialization is removed. Random grouping retains relation profiles and the role-conditioned communication pathway, reaching MRR 0.623. Structural grouping adds a further 0.021 overall MRR, with improvements in each benchmark group.

Variability is larger on DBP: the full model has MRR $0.392\pm0.060$, compared with $0.391\pm0.072$ without role-guided initialization. The almost unchanged mean on this group contrasts with the decreases on OpenEA and SRPRS. The benefit of initialization is therefore benchmark dependent, whereas removing role-pair channels reduces MRR in all three groups.

\paragraph{Held-out dataset instances.}
Table~\ref{tab:unseen27} excludes the two pretraining datasets, D--W-15K-V1 and EN--DE-15K-V1. On the remaining 27 instances, frozen \method{} reaches MRR 0.637, H@1 0.557, and H@10 0.784, exceeding the EAFM rerun by 0.142, 0.150, and 0.119. Its MRR is close to the all-dataset mean of 0.644, so the aggregate advantage remains when the source instances are excluded.
\newpage
\paragraph{Supervised EA comparison.}
Table~\ref{tab:supervised-ea} compares finetuned \method{} with RREA \cite{mao2020rrea} and Dual-AMN \cite{mao2021dualamn}, trained separately for each target KG pair. Cosine-scored RREA and Dual-AMN reach overall MRR 0.752 and 0.760, respectively, compared with 0.755 for \method{}. The latter achieves the highest overall H@10 among these three rows, at 0.894 versus 0.888 and 0.885.

\paragraph{Effect of scoring.}
Cross-domain similarity local scaling (CSLS) \cite{lample2018csls} raises overall MRR to 0.779 for RREA and 0.785 for Dual-AMN, both above finetuned \method{}. RREA with CSLS achieves the highest overall H@10, at 0.906, while Dual-AMN with CSLS achieves the highest overall MRR. The strongest method also varies by benchmark: RREA with CSLS leads on DBP, whereas Dual-AMN with CSLS leads OpenEA in both metrics. These results place target-specific adaptation alongside strong supervised alternatives and show the substantial contribution of the scoring rule for embedding-based EA.

\paragraph{Benchmark-level differences.}
Against the cosine-scored baselines, \method{} reaches MRR 0.778 on OpenEA, between RREA's 0.765 and Dual-AMN's 0.782. Its DBP MRR of 0.739 likewise falls between the two baselines. On SRPRS, both supervised models have higher MRR. The overall averages thus combine different strengths across graph families.
\clearpage
\end{document}